\documentclass{article}
\usepackage{spconf,amsmath,graphicx}

\usepackage{enumitem}
\setlist{nosep, leftmargin=14pt}

\usepackage{mwe} 
\usepackage{amsmath,amssymb}
\usepackage{booktabs}
\usepackage{multirow}
\usepackage{pifont}
\usepackage{url}

\title{Lightweight 3D Medical Segmentation via Frequency Inductive Biases}
\title{Lightweight 3D Medical Segmentation via Frequency Inductive Biases}

\name{Author(s) Name(s)\thanks{Some author footnote.}}
\address{Author Affiliation(s)}

\name{\begin{tabular}[t]{c}
Amir Hossein Saleknia$^{1}$ \quad Alireza Kheyrkhah$^{1}$ \quad Hyewon Jeong$^{2}$ \\
Reza Azad$^{3}$ \quad Ulas Bagci$^{4}$ \quad Alaa Sulaiman$^{5}$
\end{tabular}}

\address{$^{1}$ Independent Researcher,
$^{2}$ Massachusetts Institute of Technology, USA,\\
$^{3}$ University of Regensburg, Germany,
$^{4}$ Northwestern University, USA,
$^{5}$ Abdora Inc., USA}

\begin{document}
%
\maketitle
\begin{abstract}
3D medical segmentation models have grown increasingly expensive, yet strong inductive biases may substitute for raw capacity. We propose \textbf{FreQUNet}, a lightweight 3D U-Net in which low learning capacity is compensated by wavelet-based frequency operations: a lossless frequency stem, information-preserving frequency downsampling, and decoder-guided frequency skips. Each stage uses a gated-modulation block that combines channel gating with axial long-range context. On abdominal CT benchmarks spanning small and large-scale datasets, FreQUNet uses only $\sim$1M parameters and $\sim$8 GFLOPs yet matches or outperforms state-of-the-art models with up to two orders of magnitude more parameters, showing the advantage is not a small-data artifact. Ablations confirm each frequency component contributes. These results indicate that strong frequency inductive biases can compensate for reduced capacity in 3D medical segmentation. Code is available at \url{https://github.com/abdora-ai/FreQUNet}.
\end{abstract}
\section{Introduction}
\label{sec:intro}

3D medical image segmentation underpins clinical tasks from organ delineation to tumor detection, and the models that perform it have grown steadily more expensive. We focus on abdominal CT, where delineation is routine and the cost of 3D models is most acute. State-of-the-art architectures routinely carry tens of millions of parameters and hundreds of GFLOPs per volume~\cite{isensee2021nnu,roy2023mednext,hatamizadeh2022unetr,hatamizadeh2021swin}, which makes them hard to deploy on clinical hardware. 


Efforts toward efficient 3D segmentation have largely designed lightweight architectures or novel blocks to recover accuracy at reduced cost~\cite{superlightnet, sadegheih2024lhu, saleknia2026triune}. These approaches share a common assumption: that a well-designed lightweight model can learn the required patterns as well as a larger one. We argue that it cannot. When capacity is limited, architectural novelty alone cannot recover the lost learning capability; the structure a large model would learn must instead be supplied directly. Much of this structure is spectral: networks fit high-frequency detail slowly~\cite{rahaman2019spectral}, and pooling and strided convolution discard it outright. Wavelet transforms supply it explicitly, losslessly, and without learned parameters~\cite{finder2024wavelet}, which motivates building our model around them.

\begin{figure}[t]
\centering
\includegraphics[width=0.8\columnwidth]{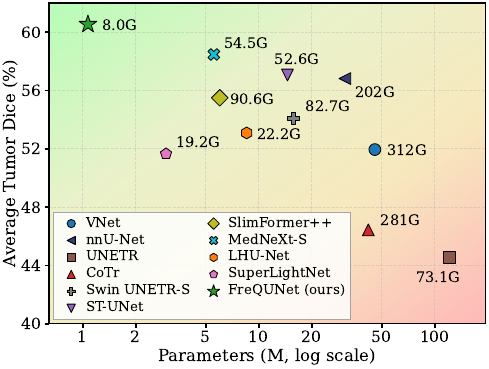}
\caption{Average tumor Dice vs.\ parameters on three CT datasets.}
\label{fig:teaser}
\end{figure}

We propose \textbf{FreQUNet}, a lightweight 3D U-Net built around three frequency components. A frequency stem replaces the full-resolution stem with a single Haar wavelet decomposition, halving resolution while preserving all eight sub-bands at minimal cost. Information-preserving downsampling replaces strided convolution with a wavelet decomposition whose bands are retained rather than averaged. Decoder-guided frequency skips decompose the encoder skip and use the decoder's low-frequency content to gate its high-frequency bands, retaining fine detail where it is useful and attenuating it where it is not. Channel mixing within each stage is handled by a gated-modulation block that combines channel gating with axial long-range context. The result is a model with roughly one million parameters and eight GFLOPs, in which the frequency operations supply the structure that the reduced capacity no longer learns. As shown in Fig.~\ref{fig:teaser}, it reaches the highest average tumor Dice among the compared methods at a fraction of their parameters and FLOPs. We evaluate FreQUNet on abdominal CT datasets at small and large scale, ablate each frequency component, and show that it matches or outperforms state-of-the-art models at a fraction of their cost.
\begin{figure*}[t]
\centering
\includegraphics[width=\linewidth]{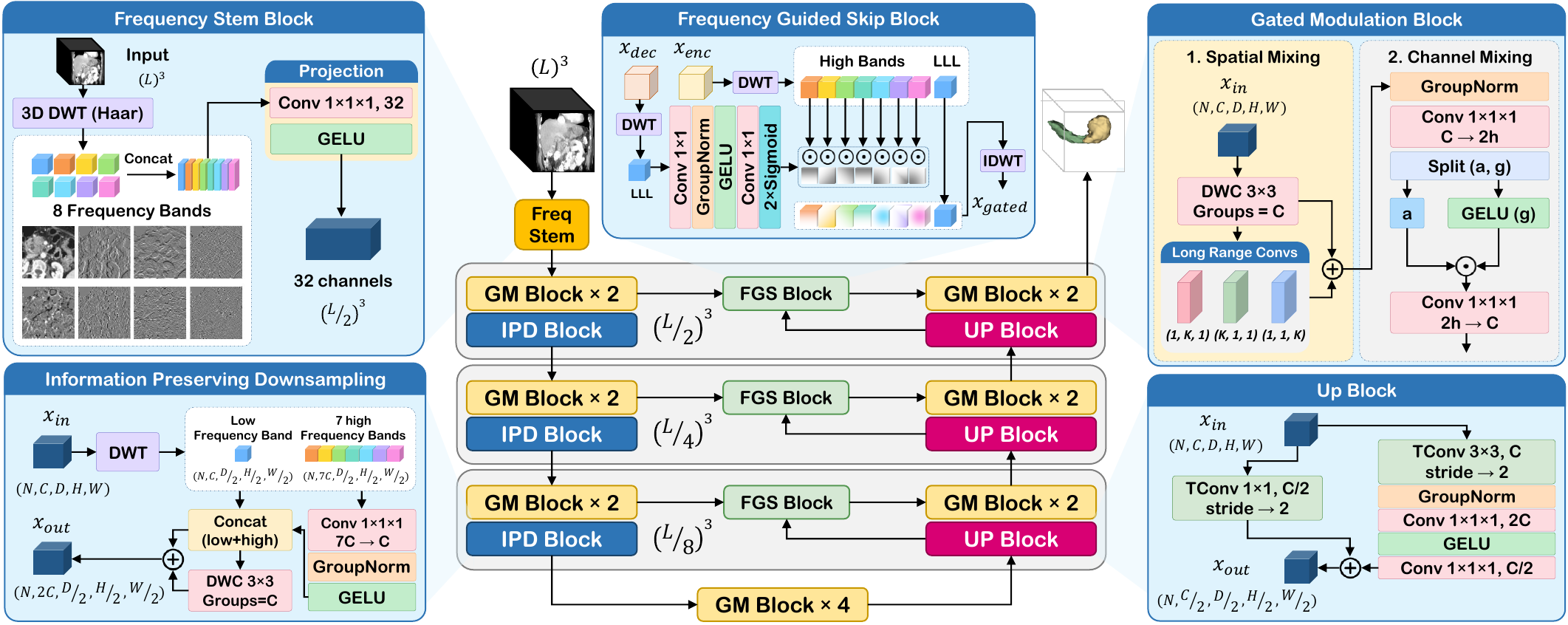}
\caption{FreQUNet, with its frequency stem, information-preserving downsampling (IPD) and frequency-guided skips (FGS).}
\label{fig:arch}
\end{figure*}

\section{Related Work}
\label{sec:related}

\textbf{3D medical image segmentation.} Accurate segmentation of organs and tumors in 3D scans is central to diagnosis and treatment planning, and abdominal CT is a common setting for it. The task is difficult: voxel spacing is anisotropic, organ boundaries are low-contrast, and lesions are small relative to the surrounding anatomy. Encoder-decoder architectures are the standard solution. U-Net~\cite{isensee2021nnu} introduced the design with skip connections, V-Net~\cite{milletari2016v} extended it to volumetric convolutions, and these remain the basis of most current systems. Self-configuring pipelines such as nnU-Net~\cite{isensee2021nnu} achieve strong accuracy, transformer-based models such as UNETR~\cite{hatamizadeh2022unetr} and Swin UNETR~\cite{hatamizadeh2021swin} add self-attention, and Mamba-based architectures such as SegMamba~\cite{segmamba2024} extend the paradigm with long-range sequential modeling. These models, however, carry tens of millions of parameters and hundreds of GFLOPs per volume, which limits deployment in hardware-constrained settings.

\noindent\textbf{Efficient 3D segmentation.} A parallel line of work seeks to recover this accuracy at reduced cost through lightweight architectures and efficient blocks. SuperLightNet~\cite{superlightnet} combines a random multi-view drop encoder with a learnable residual skip decoder at 2.97M parameters. LHU-Net~\cite{sadegheih2024lhu} alternates spatial and channel attention across encoder stages, reaching 8.53M parameters and 22.20 GFLOPs on Synapse while outperforming larger hybrid models. TriuneNet~\cite{saleknia2026triune} introduces a context block that fuses stage-adaptive dilated aggregation, deformable large-kernel attention, and space-to-depth downsampling for pancreatic tumor segmentation at 5.86M parameters. These methods reduce cost through architectural redesign, but they assume that a well-designed lightweight block can learn the required patterns as well as a larger one. We argue that this assumption does not hold: when capacity is limited, architectural novelty alone cannot recover the lost learning capability, and the missing structure must instead be supplied directly. Wavelet transforms are one such source: WTConv~\cite{finder2024wavelet} convolves in the wavelet domain, and FMC-Net~\cite{shi2025fmcnet} uses wavelets for vertebrae segmentation. These works demonstrate that frequency decompositions are effective inductive biases. We explore this direction for efficient 3D medical image segmentation, using these biases to compensate for limited learned capability.

\section{Method}
\label{sec:method}

FreQUNet is a 3D U-Net with five resolution levels in the encoder and a mirrored decoder (Fig.~\ref{fig:arch}). The input passes through a frequency stem that produces the first feature map at half resolution. The encoder then comprises three stages of gated-modulation blocks, each followed by a downsampling block. The decoder mirrors this: three upsampling blocks, each followed by a gated-modulation block stack, with encoder features reaching the decoder through frequency-guided skip connections.

\subsection{Architecture}
\label{sec:arch}

\textbf{Frequency stem.}
The first stage of the network operates at full resolution, making it account for a large share of the computation since every voxel undergoes repeated processing. Yet, much of this computation is devoted to extracting low-level features, such as edges and textures, that can be efficiently represented through a fixed frequency decomposition.
We therefore introduce a frequency stem consisting of a single-level 3D Haar decomposition followed by a \mbox{$1\times1\times1$} projection:
\begin{equation}
z = W_{1\times1\times1}\,\mathrm{cat}\big(\mathrm{DWT}(x)\big), \qquad x\in\mathbb{R}^{C_{\text{in}}\times D\times H\times W},
\end{equation}
where $\mathrm{DWT}(\cdot)$ produces eight sub-bands at half the spatial resolution along each dimension. These are concatenated along the channel dimension, yielding \(8C_{\text{in}}\) channels, before being projected to the stage-1 width. The orthonormal Haar transform preserves signal energy, 
allowing the stem to carry the low-level content the deeper layers would otherwise have to learn from scratch. 



\noindent\textbf{Gated-modulation block.}
Each stage of the network is built from gated-modulation blocks, which combine local and
long-range spatial mixing with gated channel mixing and a residual connection.
Let $\mathbf{x}\in\mathbb{R}^{C\times D\times H\times W}$ be the block input.
Spatial mixing starts from a depthwise $k\times k\times k$ convolution ($k=3$). A long-range
branch adds three 1-D depthwise convolutions of length $L$ ($L=7$), one along each axis, applied
to $\mathbf{x}$ and summed with the local output:
\begin{equation}
\mathbf{u}=\mathrm{DWConv}_{k}(\mathbf{x})+\sum_{d\in\{x,y,z\}}\mathrm{DWConv}^{(d)}_{L}(\mathbf{x}).
\end{equation}
The long-range kernels are zero-initialized, so training starts from the local convolution alone
and the branch is learned only where it helps. It extends the receptive field along each axis at a
cost of $3LC$ parameters.
Channel mixing is gated. After a channel-wise group normalization ($\mathrm{GN}$, one group per
channel), a \mbox{$1\times1\times1$} convolution maps the $C$ channels to $2h$ channels, where
$h=\max(1,\operatorname{round}(rC))$ and $r$ is a single capacity ratio. The result is split into a
value branch $\mathbf{a}$ and a gate branch $\mathbf{g}$, which are combined by the element-wise
product $\mathbf{a}\odot\mathrm{GELU}(\mathbf{g})$. A second \mbox{$1\times1\times1$} convolution
projects the $h$ channels back to the block width, and a residual connection adds the input:
\begin{equation}
[\mathbf{a};\mathbf{g}]=W_1\,\mathrm{GN}(\mathbf{u}),\qquad
\mathbf{y}=\mathbf{x}+W_2\big(\mathbf{a}\odot\mathrm{GELU}(\mathbf{g})\big).
\end{equation}

\noindent\textbf{Information-preserving downsampling.}
Pooling and stride-2 convolution are, in effect, low-pass filters: both reduce a $2\times2\times2$ neighborhood to a single value, the local mean, and so discard the high-frequency content that distinguishes small structures. Working in the frequency domain makes this explicit and lets us keep what the low-pass step throws away. We downsample with a Haar decomposition, which separates the signal into one low-frequency band and seven high-frequency bands. The low band is retained, and the seven high bands are concatenated and projected to $C$ channels, forming a unified high-frequency component that is concatenated with the low band to give $2C$ channels,
\begin{equation}
z = \mathrm{DW}_{3\times3\times3}\Big(\mathrm{cat}\big[\mathrm{LLL},\; W_{1\times1\times1}(\mathrm{High})\big]\Big),
\end{equation}
where $\mathrm{LLL}\in\mathbb{R}^{C\times\frac{D}{2}\times\frac{H}{2}\times\frac{W}{2}}$ is the low-frequency band and $\mathrm{High}\in\mathbb{R}^{7C\times\frac{D}{2}\times\frac{H}{2}\times\frac{W}{2}}$ are the seven high-frequency bands. The depthwise \mbox{$3\times3\times3$} convolution has a zero-initialized residual, so the block starts as the low band together with the unified high-frequency component.

\noindent\textbf{Frequency-guided skip.}
Each decoder stage receives the corresponding encoder feature through a skip connection. Rather than concatenating it directly, we decompose the skip into eight bands, predict one gate per high-frequency band from the decoder's low-frequency content, scale each band by its gate, and reconstruct with the inverse transform,
\begin{equation}
s = \mathrm{IWT}\big(\mathrm{LLL},\; \mathrm{High}\odot g(\mathrm{dec})\big),
\end{equation}
\begin{equation}
g(\mathrm{dec}) = 2\,\sigma\big(W_{2}\,\mathrm{GELU}(\mathrm{GN}(W_{1}\,\mathrm{dec}))\big),
\end{equation}
where $\mathrm{LLL}$ passes through unchanged, so the skip always carries its coarse structure, and only the high-frequency detail is modulated. The last layer of $g$ is zero-initialized, so every gate starts at exactly one and the skip starts as the identity. The decoder therefore decides which high-frequency detail of the encoder features to keep, guided by the context it has already accumulated.

\begin{table*}[t]
\centering
\caption{Comparison on three abdominal CT datasets (Dice, \%). Avg.\ Tumor is the mean of the three tumor Dice scores. CPU Time is the per-patch inference latency for a single $96\times96\times96$ input (batch size 1, fp32) on one thread of an AMD EPYC 9254 CPU, reported as the median of 5 runs after 2 warm-up iterations.}
\label{tab:main}
\renewcommand{\arraystretch}{1.05}
\setlength{\tabcolsep}{0pt}
\small
\begin{tabular*}{\textwidth}{@{\extracolsep{\fill}}lcccccccccc@{}}
\toprule
 & & & & \multicolumn{2}{c}{Pancreas (MSD)} & \multicolumn{2}{c}{Hepatic Vessel (MSD)} & \multicolumn{2}{c}{PANORAMA} & \\
\cmidrule(lr){5-6}\cmidrule(lr){7-8}\cmidrule(lr){9-10}
Method & Params (M)$\downarrow$ & FLOPs (G)$\downarrow$ & CPU Time (s)$\downarrow$ & Pancreas$\uparrow$ & Tumor$\uparrow$ & Vessel$\uparrow$ & Tumor$\uparrow$ & Pancreas$\uparrow$ & Tumor$\uparrow$ & Avg.\ Tumor$\uparrow$ \\
\midrule
VNet~\cite{milletari2016v}                & 45.60  & 312.15 & 9.74  & 79.02 & 40.81 & 62.60 & 64.62 & 85.08 & 50.43 & 51.95 \\
nnU-Net~\cite{isensee2021nnu}             & 30.79  & 201.51 & 6.66  & 79.79 & 48.63 & 63.27 & 66.36 & 87.04 & 55.27 & 56.82 \\
UNETR~\cite{hatamizadeh2022unetr}         & 121.12 & 73.06  & 3.55  & 69.74 & 37.18 & 60.26 & 54.07 & 75.73 & 42.49 & 44.58 \\
CoTr~\cite{xie2021cotr}                   & 41.86  & 281.33 & 9.81  & 75.44 & 36.82 & 62.45 & 58.30 & 81.60 & 44.20 & 46.44 \\
Swin UNETR-S~\cite{hatamizadeh2021swin}   & 15.71  & 82.71  & 10.60 & 79.13 & 46.58 & 64.02 & 63.94 & 85.30 & 51.82 & 54.11 \\
ST-UNet~\cite{huang2023stu}               & 14.54  & 52.64  & 2.85  & 80.44 & 48.52 & 64.31 & 69.07 & 87.98 & 53.60 & 57.06 \\
SlimFormer++~\cite{hong2026slimformer++}  & 6.00   & 90.60  & 5.94  & 78.46 & 48.27 & 63.58 & 66.44 & 85.31 & 51.78 & 55.50 \\
MedNeXt-S~\cite{roy2023mednext}           & 5.55   & 54.53  & 8.16  & 80.63 & 50.21 & 64.22 & 70.04 & 87.52 & 55.16 & 58.47 \\
LHU-Net~\cite{sadegheih2024lhu}           & 8.53   & 22.20  & 3.52  & 80.57 & 45.08 & 63.07 & 65.16 & 86.00 & 49.02 & 53.09 \\
SuperLightNet~\cite{superlightnet}        & 2.97   & 19.23  & 5.27  & 76.52 & 45.00 & 62.13 & 59.71 & 82.47 & 50.27 & 51.66 \\
\midrule
\textbf{FreQUNet (ours)}                  & \textbf{1.07} & \textbf{8.00} & \textbf{0.95} & \textbf{80.76} & \textbf{54.01} & \textbf{64.96} & \textbf{70.77} & \textbf{88.26} & \textbf{56.85} & \textbf{60.54} \\
\bottomrule
\end{tabular*}
\end{table*}

\section{Experiments}
\label{sec:experiments}

\noindent\textbf{Datasets, metrics, and implementation.} We evaluate on three abdominal CT datasets: the MSD Pancreas (224 training, 57 validation) and Hepatic Vessel (242 training, 67 validation) tasks~\cite{antonelli2022medical}, and the tumor-positive, manually annotated PANORAMA subset~\cite{alves2024panorama} with pancreas and tumor labels (320 training, 80 validation, 79 test). Volumes are clipped to $[-120, 240]$~HU, resampled to $1\times1\times1$~mm, and center-cropped with a 25-voxel margin, using $96^3$ patches and standard nnU-Net augmentation~\cite{isensee2021nnu}. All models are trained from scratch with SGD (initial LR $10^{-2}$, Nesterov momentum $0.99$, weight decay $3\times10^{-5}$), a polynomial schedule, and Dice plus cross-entropy loss for 15{,}000 iterations at batch size 8. FreQUNet uses the Haar stem, stage widths $\{32, 64, 128, 256\}$, skip gates in all three decoder stages, $r=0.75$, and the three-axis long-range branch. Splits and preprocessing code are in our repository.

\begin{figure}[t]
\centering
\includegraphics[width=0.95\linewidth]{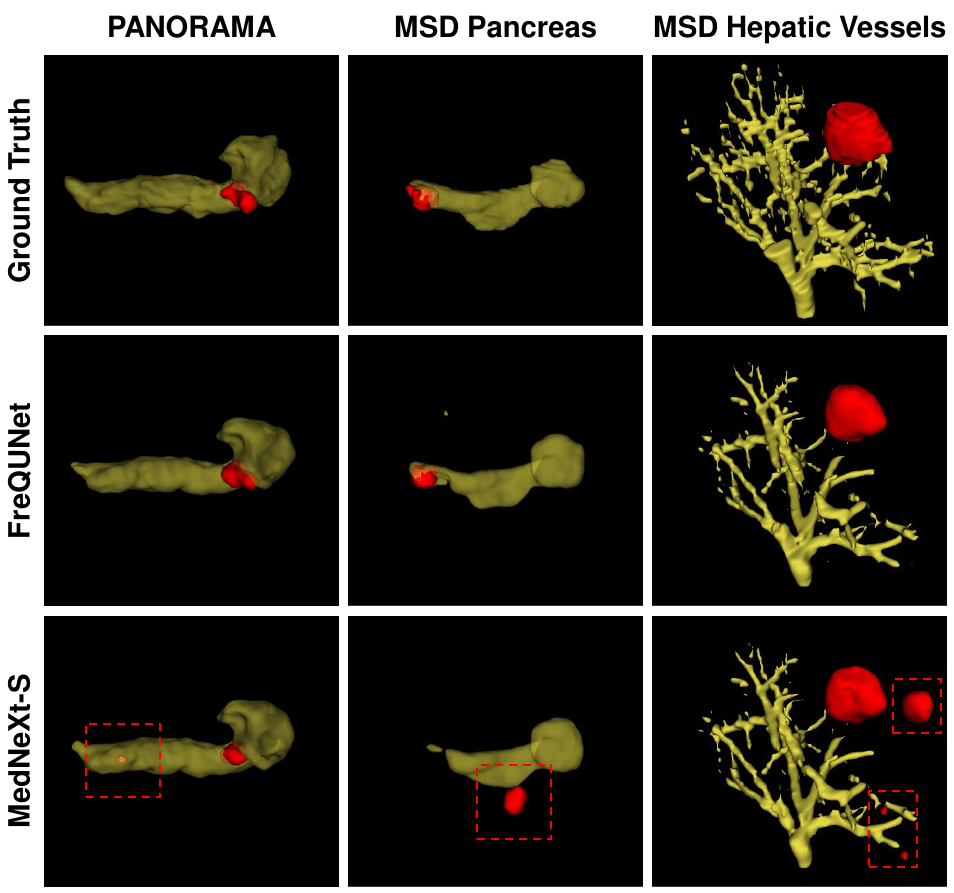}
\caption{\textbf{Qualitative comparison of 3D segmentation results between our model and MedNeXt across three datasets.} In all three datasets, the lesion (red) and the organ (yellow) are shown.}
\label{fig:qual}
\end{figure}

\noindent\textbf{Comparison with state of the art.} Table~\ref{tab:main} compares FreQUNet with ten 3D segmentation models. Despite using fewer parameters, FreQUNet achieves the best tumor Dice on all three datasets. The margin is largest against MedNeXt-S on MSD Pancreas (54.01 vs. 50.21). This gain is not limited to small-scale data: the margin holds over PANORAMA, so the advantage cannot be attributed to overfitting a limited training set. Transformer baselines trail despite larger parameter counts, and lightweight baselines trail on the tumor class, which requires fine high-frequency detail.

Fig.~\ref{fig:qual} shows representative 3D surfaces. On MSD Pancreas, MedNeXt-S detects a tumor outside the pancreas, while FreQUNet localizes it correctly. On PANORAMA, MedNeXt-S predicts a false positive in the pancreatic tail and does not precisely delineate the main tumor. On Hepatic Vessel, both methods find the tumor spot, but MedNeXt-S adds several false positives. 

\noindent\textbf{Ablation study.} Table~\ref{tab:ablation} adds components one at a time to a baseline with a \mbox{$1\times1\times1$} convolution and max pooling as the stem, average pooling (LLL) for downsampling, and plain skips. The Haar stem, FGS, and IPD raise tumor DSC by 2.12, 3.27, and 2.22 points, respectively, a total gain of 7.61, while pancreas DSC rises by 1.33.

\begin{table}[t]
\centering
\caption{Ablation on PANORAMA (Dice, \%).}
\label{tab:ablation}
\small
\renewcommand{\arraystretch}{1.05}
\setlength{\tabcolsep}{0pt}
\begin{tabular*}{\columnwidth}{@{\extracolsep{\fill}}ccccc@{}}
\toprule
Stem & FGS & IPD & Pancreas & Tumor \\
\midrule
\ding{55} & \ding{55} & \ding{55} & 86.93 & 49.24 \\
\ding{51} & \ding{55} & \ding{55} & 87.06 & 51.36 \\
\ding{51} & \ding{51} & \ding{55} & 87.76 & 54.63 \\
\ding{51} & \ding{51} & \ding{51} & \textbf{88.26} & \textbf{56.85} \\
\bottomrule
\end{tabular*}
\end{table}

\begin{table}[t]
\centering
\caption{Small tumors on PANORAMA.}
\label{tab:small}
\small
\renewcommand{\arraystretch}{1.05}
\setlength{\tabcolsep}{0pt}
\begin{tabular*}{\columnwidth}{@{\extracolsep{\fill}}lcccc@{}}
\toprule
Method & Dice$\uparrow$ & Sens.$\uparrow$ & Prec.$\uparrow$ & F1$\uparrow$ \\
\midrule
MedNeXt-S & 34.30 & 43.84 & 33.34 & 37.87 \\
SlimFormer++ & 31.90 & 46.94 & 30.35 & 36.86 \\
ST-UNet & 36.88 & 47.57 & 35.31 & 40.53 \\
Swin UNETR-S & 32.30 & 47.08 & 28.54 & 35.54 \\
\midrule
\textbf{FreQUNet} & \textbf{40.08} & \textbf{54.65} & \textbf{35.76} & \textbf{43.23} \\
\bottomrule
\end{tabular*}
\end{table}

Table~\ref{tab:small} restricts the evaluation to small tumors, those making up less than 5\% of the combined tumor and pancreas volume. FreQUNet reaches 40.08 Dice, 3.20 above the best baseline (ST-UNet), mainly because of higher sensitivity (54.65 vs.\ 47.57) at similar precision.

\section{Conclusion}
\label{sec:conclusion}

We presented FreQUNet, a lightweight 3D U-Net that compensates for reduced capacity with wavelet-based frequency operations. With only 1M parameters and 8 GFLOPs, it achieves the best tumor Dice on all three abdominal CT datasets, outperforming models with up to two orders of magnitude more parameters, and ablations confirm that each frequency component contributes. These results suggest that frequency inductive biases can not only offset lost capacity but also improve accuracy beyond what capacity alone provides in 3D medical segmentation.

\noindent\textbf{Compliance with Ethical Standards}: This study used only publicly available, open-access datasets, so no
ethical approval was required.\\
\noindent\textbf{Acknowledgments}
No funding was received for conducting this study. The authors have no
relevant financial or non-financial interests to disclose.
\bibliographystyle{IEEEbib}
\bibliography{strings,refs}

\end{document}